\documentclass[letterpaper]{article}
\usepackage{aaai2027}
\usepackage[hyphens]{url}
\usepackage{graphicx}
\usepackage{natbib}

\usepackage{caption}
\usepackage{booktabs}
\usepackage{amsmath}
\usepackage{amssymb}
\usepackage{multirow}
\usepackage{algorithm}
\usepackage{algorithmic}

\newcommand{\method}{CommitStream}
\newcommand{\bench}{OrbitScan}

\newcommand{\cd}{CD}

\newcommand{\best}[1]{\mathbf{#1}}

\usepackage{titletoc}
\titlecontents{section}
  [0em]
  {\large\bfseries}
  {\contentslabel{2.6em}}
  {}
  {\hspace{0.6em}\titlerule*[0.65pc]{.}\contentspage}
  [\vspace{2pt}]
\titlecontents{subsection}
  [2.6em]
  {\normalsize}
  {\contentslabel{3.4em}}
  {}
  {\hspace{0.6em}\titlerule*[0.65pc]{.}\contentspage}
  [\vspace{1.5pt}]

\makeatletter
\newcommand{\appendixcontents}{%
  \begin{center}
    {\LARGE\bfseries Supplementary Material\par}
    \vspace{1.1em}
    \begin{minipage}{0.78\textwidth}
      \setcounter{tocdepth}{2}
      \@starttoc{toc}
    \end{minipage}
  \end{center}
  \vspace{1.4em}}
\makeatother

\newcommand{\paperTitle}{Towards Reliable Streaming Point Cloud Completion:\\A Benchmark and a Training-Free Commitment Operator}
\author{Wang Luo\textsuperscript{\rm 1},
  Di Wu\textsuperscript{\rm 1,2}\corresponding,
  Yinlin Zhu\textsuperscript{\rm 1},
  Hengyuan Na\textsuperscript{\rm 1},\\
  Shenghao Ye\textsuperscript{\rm 3},
  Wei-Jin Huang\textsuperscript{\rm 1},
  Miao Hu\textsuperscript{\rm 1},
  Guocong Quan\textsuperscript{\rm 1}}
\affiliations{\textsuperscript{\rm 1}Sun Yat-sen University, Guangzhou, China\\
  \textsuperscript{\rm 2}Key Laboratory of Machine Intelligence and Advanced Computing (Sun Yat-sen University), Ministry of Education, China\\
  \textsuperscript{\rm 3}University of Science and Technology of China, Hefei, China\\
  luow69@mail2.sysu.edu.cn, wudi27@mail.sysu.edu.cn, zhuylin27@mail2.sysu.edu.cn, neihy@mail2.sysu.edu.cn,\\
  ssh0321y@mail.ustc.edu.cn, huangwj235@mail2.sysu.edu.cn, humiao5@mail.sysu.edu.cn, quangc@mail.sysu.edu.cn}

\title{\paperTitle}

\begin{document}

\maketitle

\begin{abstract}
Point cloud completion is typically formulated as single-shot
prediction on a fixed input, whereas real scans arrive sequentially
and intermediate completions may be used immediately. Re-applying
single-shot models to growing scans causes repeated retraction of
already-correct geometry, an instability hidden by final-frame
metrics. We formulate \emph{streaming point cloud completion} and
introduce \bench{}, a benchmark evaluating temporal reliability over
growing scans via Held for geometry persistence and take-back for the
retraction of scan-supported correct predictions. Evaluating thirteen
public completion backbones reveals a consistent gap between
final-frame accuracy and streaming reliability. Preventing retraction
is challenging because freezing early outputs locks in sparse-view
errors, while repeated extrapolations on unseen surfaces can still be
wrong. Observing that predicted points carry unequal evidential
support, we decouple a monotonically growing committed set from an
editable complement revised independently by a frozen backbone. We
instantiate this principle in \method{}, a training-free commitment
framework that admits observation-supported and locally consistent
in-band points while capping extrapolations under a cumulative budget
and per-frame capacity limits. When observations lie on the target
surface, this budget bounds commitment error at every frame without
evicting earlier points. On clean scans, \method{} improves
Held and reduces take-back across all thirteen frozen backbones. On
AdaPoinTr, it raises Held from $5.82\%$ to $42.56\%$, cuts take-back
by $93.5\%$, and lowers the final-frame Chamfer distance by $1.5\%$.
\end{abstract}

\begin{links}
    \link{Code}{https://github.com/RobWonn/StreamingPCC}
\end{links}

\section{Introduction}

\begin{figure}[t!]
\centering
\includegraphics[width=0.98\columnwidth]{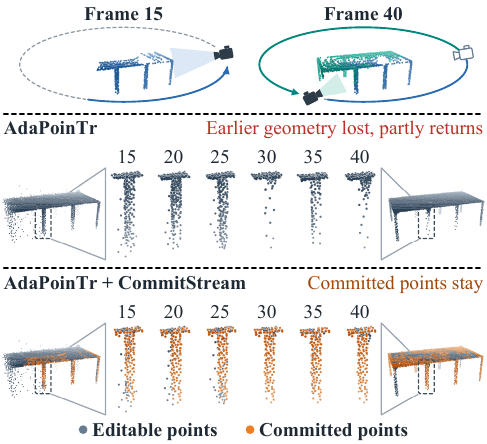}
\caption{As the scan grows, AdaPoinTr loses a completed table leg,
but \method{} keeps it committed (orange).}
\label{fig:hero}
\end{figure}

Point cloud completion infers missing 3D geometry from partial
observations. Recent models achieve high accuracy on fixed
inputs~\citep{pcn,pointr,adapointr,seedformer}. In practice, depth
sensors, mobile LiDARs, and scanning robots collect views
sequentially~\citep{kinectfusion,scannet,arkitscenes,pcnbv}.
Robots often act on intermediate 3D estimates. Humanoids respond
to a partner's changing pose~\citep{Huang_2026_CVPR}, while grasp
planners infer contact regions from partial scans~\citep{tosc}.
A single-shot model recomputes the entire shape from the accumulated
scan at each step and may repeatedly retract correct geometry
(Figure~\ref{fig:hero}). Conventional benchmarks score only a static or final
output~\citep{pcn,fscore3d,dcd}, leaving this instability unmeasured.
We therefore formulate \emph{streaming point cloud completion} to
evaluate and improve temporal reliability without sacrificing accuracy.

Achieving temporal reliability during a growing scan is challenging
for two reasons. First, preventing retraction cannot be solved by
simply suppressing updates, since not every cross-frame revision is
harmful. Freezing early predictions eliminates retraction, yet
permanently locks in errors made under sparse observations that should
be revised as new views arrive. Second, identifying which predictions
are safe to preserve irreversibly is difficult even with temporal
consistency. A completer can repeatedly hallucinate an unobserved
surface before the scanner reaches it, and committing such
extrapolations introduces permanent errors that final-frame metrics
can later dilute. Streaming completion thus requires sequence-level
evaluation and a selective mechanism that separates reliable geometry
from uncertain extrapolations while bounding commitment risk at every
frame.

Our key insight is that predicted geometry in a growing scan carries
unequal evidential support, so temporal reliability requires neither
retraining a completer nor freezing its full prediction. Instead, we
decouple each output into a monotonically growing committed set kept
unchanged and an editable complement revised independently by a frozen
backbone. Decoding solely from the accumulated scan ensures that
cross-frame agreement reflects repeated predictions rather than
self-reinforcing feedback. To prevent irreversible errors from
accumulating, we further separate observation-grounded predictions
from extrapolations supported only by cross-frame agreement beyond
the scan. Anchoring commitments to observations while bounding the
cumulative share of extrapolations directly limits commitment error at
every frame. Since every commitment persists across all subsequent
frames, both evaluation and risk control must inspect the full stream
rather than the final output alone.

Guided by this principle, we introduce the \bench{} benchmark and the
\method{} framework. \bench{} turns object completion into 40-frame
growing scans and evaluates temporal reliability via Held, which
measures the persistence of correct geometry, and take-back, which
measures how much of the preceding prediction is retracted despite
support from the current scan and ground truth. Evaluating thirteen
public backbones on \bench{} shows that all repeatedly retract
confirmed geometry, exposing a clear gap between final-frame accuracy
and streaming reliability. To close this gap, \method{} instantiates
selective commitment as a training-free operator on any frozen
backbone without modifying weights or accessing internal features. Its
evidence-tiered policy admits observation-supported and locally
consistent in-band points, caps extrapolations beyond the observed
band under a cumulative budget, and limits per-frame additions to
reserve room for future views. Under clean observations, this budget
guarantees an explicit per-frame commitment error bound without
evicting earlier points. Under depth noise or pose drift, we instead
calibrate the admission threshold for full-stream risk
control~\citep{rcps} and abstain when no candidate passes.

\textbf{Our Contributions.}
(1) \textbf{\underline{\textit{New Perspective.}}}
We formulate streaming point cloud completion, where every
intermediate prediction may be used immediately, and introduce the
\bench{} benchmark with complementary Held and take-back metrics.
Evaluating thirteen public completion backbones on \bench{} exposes a persistent
gap between final-frame accuracy and streaming reliability.
(2) \textbf{\underline{\textit{Novel Framework.}}}
We propose \method{}, a training-free commitment framework that
decouples persistent committed geometry from editable predictions on
any frozen backbone. Pairing observation support, local consensus,
capacity limits, and a cumulative extrapolation budget yields an
explicit per-frame error bound on clean scans and episode-level risk
calibration under shifts.
(3) \textbf{\underline{\textit{Superior Performance.}}}
On clean \bench{} scans, \method{} improves Held and reduces
take-back across all thirteen frozen backbones. On AdaPoinTr, it
raises Held from $5.82\%$ to $42.56\%$, cuts take-back by $93.5\%$,
and lowers the final-frame Chamfer distance by $1.5\%$.

\section{Related Work}

\subsection{Point Cloud Completion and Streaming 3D Perception}

Completion methods use folding \citep{foldingnet,pcn}, voxel grids
\citep{grnet}, query-based transformers
\citep{pointr,adapointr}, progressive refinement
\citep{seedformer,snowflakenet}, or cross-resolution attention
\citep{pointattn,crapcn}. Others use structural priors
\citep{odgnet,symmcompletion}, self-supervision \citep{p2c}, or
diffusion models \citep{simba}.

\citet{dapointr,dapointmamba,dapointrwkv} adapt Transformer,
Mamba, and RWKV models to unlabeled domains. Images supply
features \citep{iaet} or shape priors \citep{luo2026rethinking}.
Text guides multimodal fusion \citep{qgga} or routes visual
prototypes \citep{luo2026compose}. Semantic prototypes guide
scene completion \citep{protoformer}. Multi-view methods fuse
scans into a single shape \citep{zakeri2026multiview}.

Streaming 3D systems update maps \citep{kinectfusion,pointslam},
maintain state \citep{spann3r,cut3r}, adapt prompts
\citep{online3r}, model dynamics
\citep{caspr,sceneforecast}, share features across agents
\citep{where2comm}, or plan views \citep{prednbv}.
For online completion, \citet{tpcpose} measure Chamfer distance
between consecutive outputs. This symmetric metric cannot distinguish
restoring a missing table leg from removing it again.

Standard benchmarks report Chamfer distance \citep{pcn,dcd} and
F-score \citep{fscore3d}. Adversarial and real-scan studies score
outputs independently \citep{pointca,pccreal}.
\bench{} tracks the persistence and retraction of correct geometry.

\subsection{Reliable 3D Prediction and Distribution-Free Risk Control}

Shape uncertainty guides grasp planning \citep{robustgrasp} and
active scanning \citep{uncnbv}. Selective prediction trades
coverage for lower error \citep{selrisk,augrc}. Under exchangeability,
conformal prediction gives finite-sample marginal coverage \citep{vovk}.
For bounded monotone losses, risk bounds hold with high probability
\citep{rcps} or in expectation \citep{conformalrisk}.

Prior work constructs prediction sets for object keypoints
\citep{conformalpose} and sensor extrinsics \citep{cocheteux}.
In \method{}, incorrect commitments persist, yet new correct points
can lower the error fraction. A final-frame check can thus miss
earlier violations.
On clean scans, we bound the extrapolated fraction at every frame.
Under noise, we calibrate the admission threshold on complete
validation scans, counting a violation if the error fraction
exceeds the tolerance at any frame.

\section{Streaming Point Cloud Completion}
\label{sec:benchmark}

In this section, we first formulate streaming point cloud completion (Sec. 3.1), then introduce an evaluation protocol for completion accuracy and temporal reliability (Sec. 3.2), and finally describe the construction of OrbitScan (Sec. 3.3).

\subsection{Task Definition}
\label{sec:task}

In streaming point cloud completion, each episode represents a growing
scan of one object. At frame $t$, a new view $v_t$ updates the
observations as $O_t=O_{t-1}\oplus v_t$, where $\oplus$ denotes point
set concatenation. Given $O_t$, a method produces a native streaming
output $\widetilde{G}_t$ and may retain state across frames, provided
that it accepts and emits point sets. The task therefore produces a
sequence $\{\widetilde{G}_t\}_{t=1}^{T}$, where each output estimates
the complete object from current evidence. Since an intermediate
prediction may be used immediately by downstream modules, evaluation must capture both final
accuracy and temporal behavior throughout the scan.

\subsection{Evaluation Protocol}
\label{sec:evaluation}

We construct parity-controlled outputs for accuracy evaluation and
measure temporal reliability directly on the native stream using Held
and take-back. Let $d(x,X)=\min_{y\in X}\|x-y\|_2$ denote point-to-set
distance.

\paragraph{Observation parity.}
To compare unseen-geometry completion under a common point budget, we
combine the shared observations $O_t$ with at most $N_p$ points selected
from the native prediction $\widetilde{G}_t$:
\begin{equation}
\begin{aligned}
G_t
&=
\Pi_{N_p}\!\left(\widetilde{G}_t;O_t\right),
&
F_t
&=
O_t\oplus G_t,
&
|G_t|
&\leq N_p.
\end{aligned}
\label{eq:parity-output}
\end{equation}
Here, $G_t$ is the budgeted prediction and $F_t$ is the
parity-controlled full output. The selector
$\Pi_{N_p}$ prioritizes points farthest from $O_t$, emphasizing
geometry absent from observations. Methods thus cannot gain accuracy by emitting more points. Temporal metrics use
$\widetilde{G}_t$ before truncation, so evaluator-side normalization
is not counted as a revision.

\paragraph{Completion accuracy.}
We evaluate $F_T$ using Chamfer distance and F-score
\citep{fscore3d}. For episode $i$, let $S_i$ be the ground-truth
surface and let $V_{i,t}\subseteq S_i$ be its visible part at frame
$t$. We define the surface that remains unseen throughout the episode
as
\begin{equation}
S_i^{\mathrm{unseen}}
=
S_i\setminus
\bigcup_{t=1}^{T}V_{i,t}.
\label{eq:surface-regions}
\end{equation}
Chamfer distance averages the two directed mean nearest-neighbor
distances between $F_T$ and $S_i$. Unseen \cd\ averages $d(x,F_T)$
over $x\in S_i^{\mathrm{unseen}}$ for episodes with unseen targets.

\paragraph{Held surface.}
Correct geometry should persist as new observations arrive, which
final-frame accuracy cannot capture. Let
$\mathcal{W}_t^{(k)}=\{t-k+1,\ldots,t-1\}$ denote the preceding
$k-1$ frames. We define the geometry at frame $t$ that persists
throughout this window within a tolerance $\eta$ as
\begin{equation}
H_{i,t}^{(k)}
=
\left\{
x\in\widetilde{G}_{i,t}
\;\middle|\;
\max_{s\in\mathcal{W}_t^{(k)}}
d\!\left(x,\widetilde{G}_{i,s}\right)<\eta
\right\}.
\label{eq:held-surface}
\end{equation}
We score it with F-score and report the full-sequence average
\begin{equation}
\begin{aligned}
\mathrm{HS}_t^{(k)}
&=
\frac{100}{N}\sum_{i=1}^{N}
\mathrm{FScore}
\left(H_{i,t}^{(k)},S_i\right),
\\
\mathrm{Held}^{(k)}
&=
\frac{1}{T-k+1}
\sum_{t=k}^{T}\mathrm{HS}_t^{(k)}.
\end{aligned}
\label{eq:held}
\end{equation}
Held is reported as a percentage and rewards geometry only when it is both
correct and temporally persistent.

\paragraph{Take-back.}
Take-back measures whether previously predicted geometry is removed
after being supported by the observations available at frame $t$ and
confirmed by the ground truth. At
frame $t\geq2$, we
define the confirmed points from the previous prediction and the
subset retracted at the current frame as
\begin{equation}
\begin{aligned}
C_{i,t-1}
&=
\left\{
x\in\widetilde{G}_{i,t-1}
\;\middle|\;
\substack{
d(x,O_{i,t})<r_{\mathrm{obs}}^{\mathrm{tb}},\\[-1pt]
d(x,S_i)<r_{\mathrm{gt}}^{\mathrm{tb}}
}
\right\},
\\
R_{i,t}
&=
\left\{
x\in C_{i,t-1}
\;\middle|\;
d\!\left(x,\widetilde{G}_{i,t}\right)>\theta
\right\},
\end{aligned}
\label{eq:takeback-sets}
\end{equation}
where $r_{\mathrm{obs}}^{\mathrm{tb}}$ and $r_{\mathrm{gt}}^{\mathrm{tb}}$
are support radii and $\theta$ is a retraction threshold. Let
$\mathcal{V}=\{(i,t)\mid 2\leq t\leq T,\ |C_{i,t-1}|>0\}$
denote the valid episode--frame pairs. Take-back is their average
retraction rate:
\begin{equation}
\mathrm{TB}
=
\frac{100}{|\mathcal{V}|}
\sum_{(i,t)\in\mathcal{V}}
\frac{|R_{i,t}|}{|C_{i,t-1}|}.
\label{eq:takeback}
\end{equation}
Reported as a percentage, take-back penalizes only the
retraction of supported correct geometry, complementing Held.

\paragraph{Metric complementarity.}
No single metric suffices. Freezing an early output never retracts
geometry but cannot improve as views arrive, whereas re-decoding at
every frame tracks new evidence but retracts correct geometry. On AdaPoinTr, freezing the first nonempty prediction reaches $58.11\%$ Held but nearly doubles the final \cd\ of re-decoding, which retains only $5.82\%$ Held (supplement). A reliable streaming completer must therefore combine strong final accuracy with high Held and low take-back.

\subsection{\bench\ Construction}
\label{sec:orbitscan}

\paragraph{Source objects and splits.}
\bench\ uses complete ShapeNet surfaces~\citep{shapenet} as ground
truth for eight categories. We use 21,642 training, 4,631 validation,
and 4,663 test episodes. Each episode follows one object over
40 frames with $O_1\subseteq\cdots\subseteq O_{40}$. The camera
completes one orbit, and each view delivers about 119 visible points
on average, so early scans are sparse. The supplement details the fixed camera intrinsics and other scan parameters.

\paragraph{Persistent unseen surface.}
After one orbit, $20.06\%$ of the target surface remains unseen on
average across test episodes. In 817 of 4,663 episodes ($17.52\%$),
more than one third remains unseen. These regions require inference
throughout the scan, allowing us to measure whether correctly
inferred geometry persists as observations accumulate. The supplement reports the unseen fraction for each category.

\begin{figure*}[t]
\centering
\includegraphics[width=6.875in]{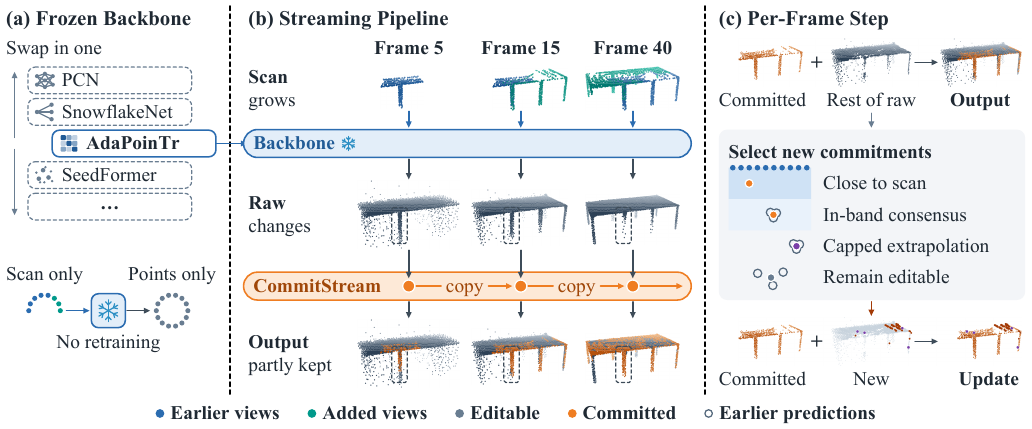}
\caption{\method{} overview. (a) A frozen backbone completes the accumulated scan.
(b) As the scan grows, predictions change, but committed points persist.
(c) Each frame, \method{} emits the output, then commits selected editable points.}
\label{fig:method}
\end{figure*}

\section{\method}
\label{sec:method}

A point that a completer predicts repeatedly may still be wrong.
For example, a symmetric shape can suggest a plausible rear surface
long before the scanner reaches it. \method\ uses repeated predictions
as evidence for retaining such points, but limits how much of the
committed set can rely on this evidence alone. A separate limit on
new commitments leaves room for later views. Neither limit requires
access to the host's features or changes to its weights.
Figure~\ref{fig:method} illustrates this process with AdaPoinTr as the host.

\subsection{Monotone Commitment}
\label{sec:monotone-commitment}

Let $B_{t-1}$ contain all points committed before frame $t$, with
$B_0=\emptyset$. The frozen host $f$ takes only the accumulated
observations as input, resampled by $\operatorname{Sub}$ to its input
size. Its raw prediction is
\begin{equation}
P_t=f\!\left(\operatorname{Sub}(O_t)\right).
\label{eq:host-input}
\end{equation}
The host never sees $B_{t-1}$, so a match across frames reflects
repeated predictions, not feedback from the committed set.

We copy the committed points and fill the rest of the output with
current predictions farther than a distance $\delta$ from them.
Writing $d(x,\emptyset)=+\infty$, we obtain
\begin{equation}
\begin{aligned}
D_t &= \{x\in P_t\mid d(x,B_{t-1})>\delta\},\\
\widetilde G_t &= B_{t-1}\oplus D_t,\qquad
B_t = B_{t-1}\oplus A_t .
\end{aligned}
\label{eq:monotone-commitment}
\end{equation}
We emit $\widetilde G_t$ before appending the new commitments
$A_t\subseteq D_t$. Thus, each admitted point already appears in
the current output and is copied unchanged into every later output.
Other points in $D_t$ remain editable and may be revised later.

\begin{algorithm}[t]
\caption{\method\ on a growing scan}
\label{alg:commitstream}
\begin{algorithmic}[1]
\small
\REQUIRE Frozen host $f$, views $v_1,\ldots,v_T$, threshold $\tau$,
extrapolation budget $b$
\STATE $B_0,O_0\leftarrow\emptyset$ and $N_0,U_0\leftarrow 0$
\FOR{$t=1$ to $T$}
    \STATE $O_t\leftarrow O_{t-1}\oplus v_t$
    \STATE Form $P_t,D_t$ and emit $\widetilde G_t$ by
    Eqs.~\eqref{eq:host-input}--\eqref{eq:monotone-commitment}
    \STATE $H_t,E_t\leftarrow\emptyset$ and $N_t\leftarrow N_{t-1}$
    \IF{$t>1$ and $O_t\ne\emptyset$}
        \STATE Form pools $C_t,X_t$ by Eq.~\eqref{eq:point-admission}
        \STATE Draw up to $m_h$ points of $C_t$ uniformly as $H_t$
        \STATE $N_t\leftarrow N_t+|H_t|$, then compute $K_t$ by Eq.~\eqref{eq:budget}
        \STATE Take up to $K_t$ points of $X_t$ with smallest $c_t$
        as $E_t$
    \ENDIF
    \STATE $U_t\leftarrow U_{t-1}+|E_t|$
    \STATE $B_t\leftarrow B_{t-1}\oplus H_t\oplus E_t$
    \STATE Retain the last $w$ predictions from nonempty prefixes
\ENDFOR
\end{algorithmic}
\end{algorithm}

\subsection{Admission with Bounded Extrapolation}
\label{sec:point-admission}

\paragraph{Two sources of evidence.}
For a candidate $x\in D_t$, let $a_t(x)$ measure its distance to
the scan and $c_t(x)$ its worst match across the previous $w$ raw
predictions,
\begin{equation}
a_t(x)=d(x,O_t),\qquad
c_t(x)=\max_{1\le j\le w}d(x,P_{t-j}).
\label{eq:consensus-score}
\end{equation}
We set $c_t(x)=+\infty$ until $w$ predictions from nonempty
prefixes are available. A single poor match then rules out consensus.
With length scales $\sigma_s<\sigma_c$, the shared threshold $\tau$
gives two distance cutoffs
\begin{equation}
r_s=-\sigma_s\ln\tau,\qquad
r_c=-\sigma_c\ln\tau.
\label{eq:support-score}
\end{equation}
Points within $r_s$ of an observation qualify immediately, and agreement
with all $w$ predictions extends this region up to $\delta$.
Beyond it, even a consistent prediction is an extrapolation.

\paragraph{Allocating commitments.}
We leave the first frame editable ($A_1=\emptyset$). From frame 2
onward, we partition eligible points into two pools, suppressing
the argument $x$ in the distance tests,
\begin{equation}
\begin{aligned}
C_t &= \{x\in D_t\mid a_t<r_s
       \ \lor\ (a_t<\delta\ \land\ c_t<r_c)\},\\
X_t &= \{x\in D_t\mid a_t\ge\delta\ \land\ c_t<r_c\}.
\end{aligned}
\label{eq:point-admission}
\end{equation}
For all thresholds we use, $r_s<\delta$. Each update adds at most $m$
points. We sample up to $m_h<m$ points of $C_t$ as $H_t$, reserving at least $m-m_h$ slots for extrapolations.

Let $N_t=N_{t-1}+|H_t|$ count all in-band admissions through
frame $t$ and $U_{t-1}$ count earlier extrapolations. To limit
the cumulative extrapolated fraction to $b$, we allow
\begin{equation}
K_t=\min\!\left\{m-|H_t|,\
\left\lfloor\frac{bN_t}{1-b}\right\rfloor-U_{t-1}
\right\}
\label{eq:budget}
\end{equation}
new extrapolations. We take the $\min(K_t,|X_t|)$ candidates
with smallest $c_t$ as
$E_t$ and append $A_t=H_t\oplus E_t$. We set $m=\lfloor N_p/(T-1)\rfloor$, so the committed set never
exceeds $N_p$ points and no update evicts an earlier commitment. Setting $b=0$ commits only in-band points, while a larger $b$ trades risk for coverage of surfaces the scan has not reached.

\subsection{Full-Stream Commitment Risk}
\label{sec:risk-calibration}

For episode $i$ with ground truth $S_i$, define the post-update
error fraction $q_{i,t}$, peak error $M_i$, and violation $L_i$ by
\begin{equation}
\begin{aligned}
q_{i,t} &=
\frac{\sum_{x\in B_{i,t}}\mathbb{I}[d(x,S_i)>\delta]}
     {\max(1,|B_{i,t}|)},\\
M_i &= \max_{1\le t\le T} q_{i,t},\qquad
L_i=\mathbb{I}[M_i>\varepsilon].
\end{aligned}
\label{eq:stream-risk}
\end{equation}
The mean of $M_i$ measures error severity. The mean of $L_i$
estimates how often a scan exceeds the tolerance, even briefly.

\paragraph{Clean observations.}
On clean \bench\ scans, $O_{i,t}\subseteq S_i$. Every point selected
from $C_t$ is therefore within $\delta$ of $S_i$. Even if all
extrapolations are wrong, Eq.~\eqref{eq:budget} gives, at every frame,
\begin{equation}
q_{i,t}\le\frac{U_t}{\max(1,N_t+U_t)}\le b .
\label{eq:risk-guarantee}
\end{equation}
Thus $b\le\varepsilon$ rules out a violation on these scans.
This guarantee covers only the committed set, not the editable output.

\paragraph{Calibration under shift.}
Noisy observations can make an incorrect point appear supported.
We therefore evaluate the entire operator on labeled episodes from
each shifted distribution. For a candidate threshold $\tau_j$, let
$V_j=\sum_{i=1}^n L_i(\tau_j)$. We test whether the episode risk
$\Pr(L_i=1)$ is below $\beta$ using the exact binomial lower tail
\begin{equation}
p_j=\Pr(Z\le V_j),\qquad Z\sim\operatorname{Bin}(n,\beta).
\label{eq:binomial-certification}
\end{equation}
We test thresholds in order from strict to loose, stopping at the
first $p_j>\alpha$. We select the last passing value or abstain if
the first test fails. For a fixed sequence and independent episodes
from the deployment distribution, the probability of accepting any
unsafe threshold is at most $\alpha$ since doing so requires passing
the first true null. The guarantee holds separately for each type and level of shift we evaluate. If even the strictest threshold fails, \method{} commits no points and outputs the raw host predictions unchanged.

\begin{table*}[t]
\centering
{\small
\setlength{\tabcolsep}{3.4pt}
\begin{tabular}{l|ccc|ccc}
\toprule
\multicolumn{1}{c|}{\multirow{2}{*}{\textbf{Backbone}}}
& \multicolumn{3}{c|}{\textbf{Final-frame Accuracy}}
& \multicolumn{3}{c}{\textbf{Temporal Reliability}} \\
\cmidrule(lr){2-4}\cmidrule(l){5-7}
& \textbf{\cd}$\downarrow$
& \textbf{F@2\,cm}$\uparrow$
& \textbf{Unseen \cd}$\downarrow$
& \textbf{Take-back}$\downarrow$
& \textbf{Held}$\uparrow$
& \textbf{Coverage}$\uparrow$ \\
\midrule
\multicolumn{7}{c}{\textit{Shared fine-tuning recipe}} \\
\midrule
PCN~\cite{pcn}
& $14.07_{\scriptscriptstyle -0.2\%}$
& $0.783_{\scriptscriptstyle -0.4\%}$
& $20.48_{\scriptscriptstyle -0.2\%}$
& $0.380_{\scriptscriptstyle +31.0\%}$
& $35.68_{\scriptscriptstyle \phantom{1}8.9\times}$ & 70.7 \\
SnowflakeNet~\cite{snowflakenet,spd}
& $10.56_{\scriptscriptstyle \best{+4.2\%}}$
& $0.837_{\scriptscriptstyle \best{+0.8\%}}$
& $23.05_{\scriptscriptstyle -0.3\%}$
& $0.204_{\scriptscriptstyle +81.8\%}$
& $41.52_{\scriptscriptstyle \phantom{1}9.2\times}$ & 79.2 \\
CRA-PCN~\cite{crapcn}
& $\phantom{1}8.58_{\scriptscriptstyle +0.1\%}$
& $0.869_{\scriptscriptstyle -0.2\%}$
& $22.38_{\scriptscriptstyle -0.3\%}$
& $0.192_{\scriptscriptstyle +81.3\%}$
& $42.22_{\scriptscriptstyle \phantom{1}6.4\times}$ & 79.8 \\
PoinTr~\cite{pointr}
& $\phantom{1}8.74_{\scriptscriptstyle +1.1\%}$
& $0.910_{\scriptscriptstyle -0.2\%}$
& $15.06_{\scriptscriptstyle -0.9\%}$
& $0.120_{\scriptscriptstyle +43.2\%}$
& $44.97_{\scriptscriptstyle \phantom{1}1.7\times}$ & 81.3 \\
PointAttN~\cite{pointattn}
& $\phantom{1}8.36_{\scriptscriptstyle +1.3\%}$
& $0.893_{\scriptscriptstyle \approx 0\%}$
& $18.20_{\scriptscriptstyle -0.6\%}$
& $0.141_{\scriptscriptstyle +86.7\%}$
& $42.60_{\scriptscriptstyle \best{11.1\times}}$ & 80.1 \\
SeedFormer~\cite{seedformer}
& $\phantom{1}7.97_{\scriptscriptstyle -0.8\%}$
& $0.887_{\scriptscriptstyle -0.3\%}$
& $20.75_{\scriptscriptstyle -0.4\%}$
& $0.125_{\scriptscriptstyle +75.7\%}$
& $42.32_{\scriptscriptstyle \phantom{1}4.5\times}$ & 79.9 \\
GeoFormer~\cite{geoformer}
& $\phantom{1}8.20_{\scriptscriptstyle +2.4\%}$
& $0.918_{\scriptscriptstyle \approx 0\%}$
& $16.44_{\scriptscriptstyle -0.8\%}$
& $0.070_{\scriptscriptstyle +80.4\%}$
& $45.41_{\scriptscriptstyle \phantom{1}5.4\times}$ & 82.1 \\
SVDFormer~\cite{svdformer}
& $\phantom{1}7.99_{\scriptscriptstyle +0.9\%}$
& $0.909_{\scriptscriptstyle -0.1\%}$
& $16.79_{\scriptscriptstyle -0.8\%}$
& $0.107_{\scriptscriptstyle +84.8\%}$
& $43.32_{\scriptscriptstyle \best{11.1\times}}$ & 81.4 \\
SymmCompletion~\cite{symmcompletion}
& $\phantom{1}7.82_{\scriptscriptstyle +1.0\%}$
& $0.907_{\scriptscriptstyle -0.1\%}$
& $17.81_{\scriptscriptstyle -0.5\%}$
& $0.102_{\scriptscriptstyle +77.5\%}$
& $43.62_{\scriptscriptstyle \phantom{1}4.4\times}$ & 81.2 \\
ODGNet~\cite{odgnet}
& $\phantom{1}7.41_{\scriptscriptstyle -0.3\%}$
& $0.910_{\scriptscriptstyle -0.2\%}$
& $18.36_{\scriptscriptstyle -0.6\%}$
& $0.094_{\scriptscriptstyle +79.8\%}$
& $42.71_{\scriptscriptstyle \phantom{1}3.8\times}$ & 80.4 \\
AdaPoinTr~\cite{adapointr}
& $\phantom{1}7.16_{\scriptscriptstyle +1.5\%}$
& $0.927_{\scriptscriptstyle -0.1\%}$
& $15.20_{\scriptscriptstyle -0.9\%}$
& $0.113_{\scriptscriptstyle \best{+93.5\%}}$
& $42.56_{\scriptscriptstyle \phantom{1}7.3\times}$ & 80.4 \\
\midrule
\multicolumn{7}{c}{\textit{Zero-shot references}} \\
\midrule
P2C~\cite{p2c}
& $25.49_{\scriptscriptstyle \best{+1.8\%}}$
& $0.641_{\scriptscriptstyle \best{+1.0\%}}$
& $49.78_{\scriptscriptstyle \best{+0.1\%}}$
& $5.099_{\scriptscriptstyle +32.7\%}$
& $11.23_{\scriptscriptstyle 12.8\times}$ & 27.3 \\
Simba~\cite{simba}
& $21.64_{\scriptscriptstyle -10.6\%}$
& $0.823_{\scriptscriptstyle -1.0\%}$
& $23.33_{\scriptscriptstyle -0.2\%}$
& $0.131_{\scriptscriptstyle \best{+56.0\%}}$
& $45.09_{\scriptscriptstyle \best{19.6\times}}$ & 81.7 \\
\bottomrule
\end{tabular}}
\caption{Adding \method\ to 13 frozen backbones on 4,663 \bench\ test episodes.
Entries are wrapped results, and subscripts give the relative gain over
native re-decoding (a ratio for Held), where negative values indicate
deterioration. Bold marks the largest gain per group. Take-back, Held,
and coverage are percentages, and distances are scaled by $10^3$.}
\label{tab:backbone-results}
\end{table*}

\section{Experiments}
\label{sec:experiments}

In this section, we evaluate native completers and \method{} on
\bench{}. We first describe the experimental setup
(Sec.~\ref{sec:exp-setup}). Then, we aim to address the following
questions: \textbf{Q1}: How much correct geometry do native completers
retain (Sec.~\ref{sec:benchmark-results})? \textbf{Q2}: Does \method{}
improve reliability across backbones
(Sec.~\ref{sec:benchmark-results})? \textbf{Q3}: How does the
extrapolation budget affect coverage and full-stream error
(Sec.~\ref{sec:risk-results})? \textbf{Q4}: How robust is \method{} to
depth noise and pose drift (Sec.~\ref{sec:robustness-validation})?
\textbf{Q5}: How do consensus and extrapolation
contribute (Sec.~\ref{sec:admission-ablation})?

\subsection{Experimental Setup}
\label{sec:exp-setup}

\paragraph{Backbones and data.}
We wrap 13 frozen completion backbones: eleven fine-tuned on \bench{}
and two zero-shot references, P2C and Simba. Each backbone is evaluated
with and without \method{} on the same raw predictions. We study the
extrapolation budget on the validation split and compare backbones on
the 4,663 test episodes, excluding the ten with no unseen surface only
from unseen \cd. Coverage is the fraction of ever-visible target points
within 3\,cm of $B_T$. The validation and test splits, inspected during development, share three object identifiers, and training and test share 35. After removing them and repeated scans, both temporal gains persist on all 13 hosts across 4,621 test objects.

\paragraph{Implementation details.}
Every host receives 2,048 input points, sampled uniformly without
replacement from longer scans or repeated in order from shorter ones.
The evaluation uses $N_p=16{,}384$, an F-score
radius of 2\,cm, $k=5$ and $\eta=2$\,mm for Held, and
$r_{\mathrm{obs}}^{\mathrm{tb}}=4$\,cm and
$r_{\mathrm{gt}}^{\mathrm{tb}}=\theta=3$\,cm for take-back.
\method\ uses $\delta=15$\,mm, $w=3$, $\sigma_s=10$\,mm,
$\sigma_c=20$\,mm, $m_h=416$, and $m=\lfloor16{,}384/39\rfloor=420$.
In Table~\ref{tab:backbone-results}, all 13 hosts use $b=1\%$ and
$\tau=0.45$, giving $r_s=7.99$\,mm and $r_c=15.97$\,mm. We
distinguish the permitted point error $\varepsilon=1\%$ from the target
probability $\beta=1\%$ of exceeding it during a scan. Calibration tests $\tau_j=0.95,0.90,\ldots,0.45$.

\begin{figure*}[!t]
\centering
\parbox[t]{\columnwidth}{\centering
    \includegraphics[width=\columnwidth]{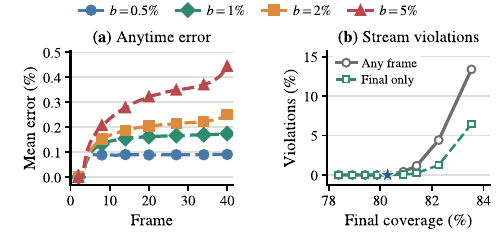}
    \caption{Effect of the extrapolation budget on (a) mean error
    per frame and (b) full-stream and final-frame violation rates
    versus final coverage. The star marks the default $b=1\%$.}
    \label{fig:risk-coverage}}\hfill
\parbox[t]{\columnwidth}{\centering
    \includegraphics[width=\columnwidth]{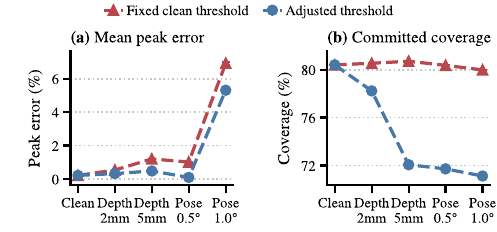}
    \caption{AdaPoinTr under depth noise and pose drift: (a) mean peak
    error and (b) final committed coverage at fixed and calibrated
    thresholds, plus strict-threshold diagnostics.}
    \label{fig:shift-robustness}}
\end{figure*}

\begin{figure*}[t]
    \centering
    \includegraphics[width=6.875in]{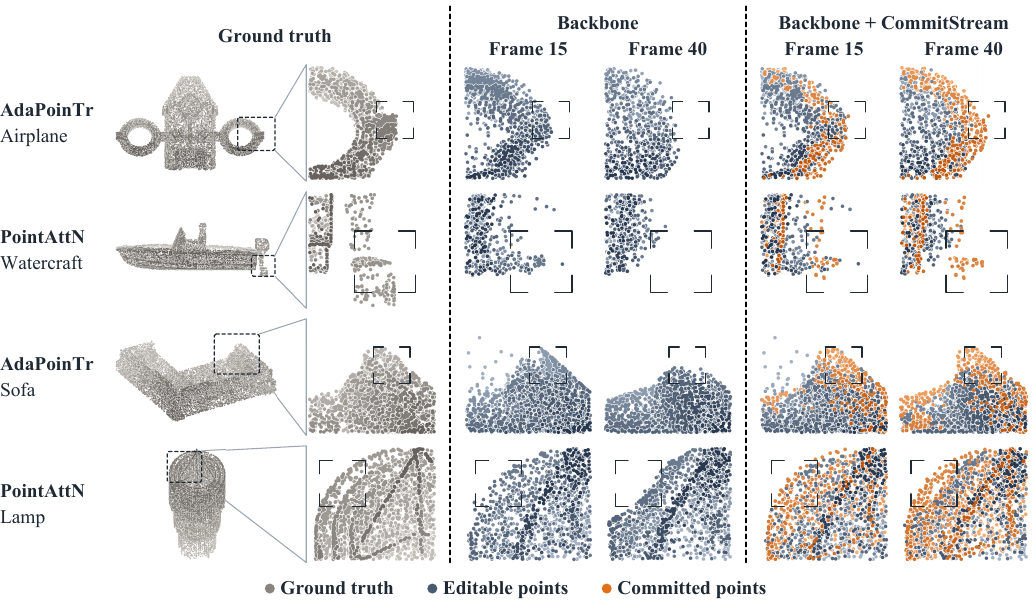}
    \caption{Selected \bench{} test examples at frames 15 and 40, each row
    showing one region from a fixed view. Brackets mark geometry the
    backbone later retracts. With \method{}, orange points are committed
    and blue points remain editable.}
    \label{fig:qualitative}
\end{figure*}

\subsection{Reliability Across Backbones (Q1 \& Q2)}
\label{sec:benchmark-results}

To answer \textbf{Q1} and \textbf{Q2}, we evaluate all 13 backbones with and without \method{}. Native completers with
similar final accuracy differ markedly in what they preserve: PoinTr
and SVDFormer both reach an F-score near $0.91$, yet their native Held
scores are $26.68\%$ and $3.89\%$, respectively. All 13 hosts retract
some confirmed geometry, and native take-back ranges from $0.21\%$ to
$1.73\%$ among the fine-tuned hosts. Final accuracy thus hides large gaps in temporal reliability.

As shown in Table~\ref{tab:backbone-results}, \method\ improves Held
and reduces take-back on every host. For the 11 fine-tuned hosts, Held
grows $1.7$--$11.1\times$ and take-back falls by
$31.0\%$--$93.5\%$. On AdaPoinTr, Held rises from $5.82\%$ to $42.56\%$
and take-back falls from $1.728\%$ to $0.113\%$. As predicted by
Eq.~\eqref{eq:risk-guarantee}, no host incurs a violation on either
clean split.

The accuracy cost depends on the host. Final \cd\ improves on eight of
the eleven fine-tuned hosts, including AdaPoinTr ($7.27$ to $7.16$),
while unseen \cd\ increases on all eleven by at most $0.91\%$. The
largest cost occurs on zero-shot Simba, where a $19.6\times$ gain in
Held accompanies a $10.6\%$ increase in final \cd. Zero-shot P2C predicts only 2,048 points per frame, and its committed set covers just $27.3\%$ of the visible surface, so even after a $12.8\times$ gain, its Held remains at $11.23\%$.

Figure~\ref{fig:qualitative} illustrates how retractions affect local
structure. PointAttN completes part of a vertical structure at the stern at frame 15 but loses it by frame 40, whereas \method{} retains
its upper portion. Both miss the lower tip. AdaPoinTr likewise cuts off a sofa corner that \method{} preserves.

\subsection{Anytime Reliability and Coverage (Q3)}
\label{sec:risk-results}

To answer \textbf{Q3}, we replay AdaPoinTr predictions on the 4,631
clean validation scans at nine budgets from $0$ to $5\%$, keeping all other settings fixed. Budgets above $1\%$
serve as stress tests. As shown in Figure~\ref{fig:risk-coverage}a,
raising $b$ from $0$ to $1\%$ increases coverage from $78.38\%$ to
$80.28\%$ without any violation, while the mean frame-wise error peaks
at only $0.174\%$.

However, a low average can hide failures on individual scans. At
$b=2\%$, coverage reaches $81.41\%$ and the mean error never exceeds
$0.26\%$, yet 54 scans exceed the $1\%$ tolerance at some frame,
versus only 11 at the final frame (Figure~\ref{fig:risk-coverage}b).
Because later correct commitments dilute earlier errors, a final-frame check misses 43 of the 54 violations. This highlights the need to bound risk over the full stream.

\subsection{Robustness to Observation Shift (Q4)}
\label{sec:robustness-validation}

To answer \textbf{Q4}, we perturb each view of the test episodes before accumulation and rerun AdaPoinTr. Depth noise displaces each point along
its camera ray with a standard deviation of 2 or 5\,mm, and pose drift
accumulates random per-frame rotations and translations at nominal
levels of $0.5^\circ$ and $1.0^\circ$.
Figure~\ref{fig:shift-robustness} reports the mean and sample standard
deviation over three perturbation seeds.

\textbf{Fixed threshold.} At $\tau=0.45$ (red), coverage stays within 0.31 percentage points of the clean value ($80.40\%$) under 2 and 5\,mm noise and $0.5^\circ$ drift, while mean peak error rises from $0.21\%$ to $0.53\%$, $1.20\%$, and $1.01\%$, respectively. Under $1.0^\circ$ drift, mean peak error reaches $6.92\%$ while coverage stays at $79.98\%$, so coverage alone can hide misalignment.

\textbf{Calibrated threshold.} For the blue curve, we calibrate $\tau$
separately for each shift on 2,000 labeled validation scans whose identifiers are disjoint from the test split. Under 2\,mm noise, the selected $\tau=0.60$
reduces the test violation rate from $7.16\%$ to $0.49\%$ while
retaining $78.23\%$ coverage. For the other three shifts, even the
strictest threshold ($\tau=0.95$) fails calibration, so \method{}
abstains, and we plot it for diagnosis only. It lowers mean peak error,
but test violation rates remain $7.51\%$, $1.99\%$, and $62.14\%$ for
5\,mm noise, $0.5^\circ$ drift, and $1.0^\circ$ drift, with coverage of
only $71.12\%$--$72.06\%$. We attribute this to shared alignment
errors: a stricter threshold filters isolated depth errors, but
successive predictions can agree on a surface displaced by persistent
pose drift.

\subsection{Admission Design Analysis (Q5)}
\label{sec:admission-ablation}

To answer \textbf{Q5}, we ablate the two admission rules on the same AdaPoinTr test predictions. All variants admit points within $r_s$ of observations and keep the per-update limits. In-band consensus (C) extends support to $\delta$ for points matching all $w$ previous predictions, and bounded extrapolation (E) admits such matches beyond the band within the budget $b$, even when C is off. As shown in Table~\ref{tab:admission-ablation}, each rule improves persistence on its own: relative to support alone, C raises Held by 2.37 percentage points and E by 1.64. Combining them raises Held from $38.70\%$ to $42.56\%$ and coverage from $75.49\%$ to $80.40\%$, indicating that the two rules are complementary. Meanwhile, take-back and unseen \cd\ barely change, and no variant incurs a violation on the clean test scans.

\begin{table}[t]
\centering
{\small
\setlength{\tabcolsep}{3.5pt}
\begin{tabular*}{\columnwidth}{@{\extracolsep{\fill}}l|cccc}
\toprule
\textbf{Variant} & \textbf{Unseen \cd}$\downarrow$
& \textbf{TB}$\downarrow$ & \textbf{Held}$\uparrow$
& \textbf{Cov.}$\uparrow$ \\
\midrule
Support & $\mathbf{15.15}$ & $0.115$ & $38.70$ & $75.49$ \\
Support + C & $15.16$ & $0.114$ & $41.07$ & $78.48$ \\
Support + E & $15.18$ & $0.114$ & $40.34$ & $77.73$ \\
\midrule
Full (C + E) & $15.20$ & $\mathbf{0.113}$ & $\mathbf{42.56}$ & $\mathbf{80.40}$ \\
\bottomrule
\end{tabular*}}
\caption{Ablating consensus (C) and extrapolation (E) on AdaPoinTr.
TB is take-back, and units follow Table~\ref{tab:backbone-results}.}
\label{tab:admission-ablation}
\end{table}

\section{Conclusion}

In this paper, we present \bench{}, a benchmark that measures whether
streaming completers retain correct geometry, and \method{}, a
training-free commitment operator for frozen completion backbones.
\method{} decouples a monotonically growing committed set from an
editable complement and admits observation-supported and consistent
in-band points. To limit extrapolation risk, it caps extrapolations
under a cumulative budget that bounds commitment error at every frame
on clean scans. Extensive experiments demonstrate that \method{} raises
Held and reduces take-back on all thirteen backbones without
per-backbone tuning.

Although \method{} improves temporal reliability, its error bound
assumes exact observations, which sensor noise and pose drift can
violate. In addition, \bench{} contains only static objects with known
camera poses. Future work will explore real-world scans with uncertain
poses.

\clearpage
\appendix
\setcounter{table}{0}
\setcounter{figure}{0}
\setcounter{equation}{0}
\renewcommand{\thetable}{S\arabic{table}}
\renewcommand{\thefigure}{S\arabic{figure}}
\renewcommand{\theequation}{S\arabic{equation}}

\makeatletter
\renewcommand{\addcontentsline}[3]{\addtocontents{#1}{\protect\contentsline{#2}{#3}{\thepage}{}\protected@file@percent}}
\makeatother
\twocolumn[\appendixcontents]

\section{OrbitScan Construction and Evaluation}
\label{sec:supp-orbitscan}

\subsection{Source objects and scanner}
An episode uses 16,384 ground-truth points sampled by triangle area from a ShapeNet mesh \citep{shapenet}. Preprocessing subtracts the mean mesh vertex and scales the largest vertex radius to one. Distances in the benchmark use this normalized coordinate system, with one unit treated as one meter, so the metrics do not need the physical object dimensions. A radius of 2\,cm denotes 0.02 coordinate units.

We draw the starting azimuth, orbit direction and phases with an object-seeded generator. For frame $t=1,\ldots,40$, set $u=(t-1)/39$. The camera makes one full revolution around the object at distance 2.2 from its aim point. Its elevation is $12^\circ+6^\circ\sin(4\pi u+\phi)$ with drawn phase $\phi$. The aim point moves around the bounding-box center. Its sinusoidal offsets along the three axes have amplitudes $0.55$ times the respective half-extents, scaled by a further 0.35 on the two horizontal axes. The path returns to its initial azimuth at the last frame.

Each frame uses a pinhole camera with a $9^\circ$ half field of view and a $160\times160$ depth buffer. A frame-level working range keeps points within 0.35 units behind the nearest depth in the whole frustum. Of these, a point is visible if within 0.012 units of the front surface in its own pixel. A jittered $26\times26$ grid then delivers up to one visible point per occupied cell. The grid permits 676 returns. Across the 186,520 test frames the largest observed count is 366 and the mean is 119.47. Accumulation concatenates the delivered returns, including duplicates. An undelivered point can still be visible, so unseen CD uses the complement of the union of the 40 visibility masks rather than the set of undelivered points.

\begin{table}[t]
\centering\small
\begin{tabular*}{\columnwidth}{@{\extracolsep{\fill}}lrrrr@{}}
\toprule Category & Train & Val. & Test & Unseen (\%) \\
\midrule
Airplane & 2,753 & 591 & 596 & 12.23 \\
Cabinet & 1,092 & 234 & 237 & 15.70 \\
Car & 2,074 & 447 & 455 & 21.79 \\
Chair & 4,734 & 1,012 & 1,015 & 16.36 \\
Lamp & 1,613 & 339 & 345 & 14.05 \\
Sofa & 2,202 & 472 & 472 & 23.62 \\
Table & 5,884 & 1,262 & 1,264 & 29.73 \\
Watercraft & 1,290 & 274 & 279 & 8.79 \\
All & 21,642 & 4,631 & 4,663 & 20.06 \\
\bottomrule
\end{tabular*}
\caption{Episode counts from the three split indices and, on the test split, the mean fraction of the target surface that is never visible, which is the region that unseen CD evaluates.}
\label{tab:supp-splits}
\end{table}

\subsection{Splits and metric aggregation}
Table~\ref{tab:supp-splits} reports episode counts. The train, validation
and test indices contain 21,570, 4,627 and 4,659 distinct ShapeNet identifiers.
The train--validation, train--test and validation--test pairs share 39, 35
and 3 identifiers, respectively. As a sensitivity check, we removed test
identifiers present in either of the other splits and retained the first
episode of each remaining identifier in the fixed shuffled order. On these
4,621 objects, all thirteen hosts still gain Held and reduce take-back.
For AdaPoinTr, Held increases from 5.87\% to 42.63\% and take-back falls
from 1.714\% to 0.112\%.

Final CD is the average of the two directed mean Euclidean nearest-neighbor distances, multiplied by 1,000. F-score uses a 0.02 radius. For both metrics and unseen CD, the selector first keeps at most the $N_p=16{,}384$ predicted points farthest from the accumulated scan and then appends all observations, so the output can exceed $N_p$. Native and wrapped outputs share these observations, and the budget thus favors geometry the scan has not covered. Unseen CD uses only the direction from never-visible targets. Ten test episodes have no unseen targets, leaving 4,653 for this metric.

Held and take-back are instead computed on per-frame outputs before truncation. Held averages the F-score of persistent geometry over all 36 five-frame windows, counting an empty window or persistent subset as zero. For take-back, a point of the previous output is confirmed when it lies within 4\,cm of the current accumulated scan and within 3\,cm of the target. A confirmed point counts as retracted when its nearest current output is farther than 3\,cm. Each episode--frame pair with at least one confirmed point receives equal weight. Coverage averages over episodes the fraction of ever-visible target points within 3\,cm of the final committed set.

\section{Implementation and Runtime}
\label{sec:supp-impl}

\subsection{Host fine-tuning and checkpoints}
During fine-tuning, each training episode supplies four randomly drawn nonempty prefixes per epoch. We minimize bidirectional Chamfer distance on the dense output against the 16,384 target points. AdamW uses an effective batch size of six, learning rates $2\times10^{-4}$ for the decoder and $2\times10^{-5}$ for the encoder, weight decay $10^{-4}$, cosine decay and gradient-norm clipping at 5. All fine-tuning runs follow the same four-epoch plan, and we evaluate the last complete epoch of each run rather than an epoch ranked on validation.

Eleven hosts use OrbitScan fine-tuning. SnowflakeNet, CRA-PCN and ODGNet diverge with a non-finite loss in epoch four, also in reruns, so we evaluate epoch three. The other eight complete all four epochs. P2C uses eight category-specific 3D-EPN checkpoints and Simba uses its stage-two PCN checkpoint with 25 DDIM steps. All thirteen hosts receive 2,048 sampled input points. P2C emits 2,048 points and the other hosts emit 16,384. The release identifies the evaluated weights and split indices by their SHA-256 digests.

Each split is shuffled with NumPy seed 12345. The zero-based episode
position seeds input sampling and a separate admission generator.
Native and wrapped evaluations share the same raw host predictions.
To replay a particular run, saved predictions also fix sampling and
host inference differences that arise across devices or software versions.

\subsection{Online update and calibration}
The operator sees only observations and backbone predictions. At frame $t$ the host reads the accumulated scan without the committed state. The output first copies the previous state and appends host
predictions farther than 15\,mm from it. Updates start at frame two.
At the main threshold $\tau=0.45$, a candidate within $r_s=7.99$\,mm of the scan qualifies directly. Agreement within $r_c=15.97$\,mm in each of three
preceding raw predictions also qualifies candidates within the 15\,mm
band. At most 416 in-band points are retained per update. Candidates
outside the band compete for the remaining slots in order of their
worst three-frame match. If $N$ in-band and $U$ extrapolated points
have already been admitted, including the current in-band selection,
the cumulative allowance is $\lfloor N/99\rfloor-U$.
At most 420 points are added in any frame. The committed state therefore
holds at most $39\times420=16{,}380$ points and requires no eviction.
Every later output copies the new points unchanged, so a committed point never moves.

\paragraph{Calibration and clean risk.}
The 1\% budget limits the fraction of extrapolated commitments at
every update. On the clean benchmark each observed coordinate is a
target point. Every in-band admission is therefore within 15\,mm of
the target, and only extrapolated points can exceed that distance.
For a noisy scan the same geometric implication can fail. The
fixed-sequence test evaluates the proportion of episodes whose peak error $M_i$ exceeds $\varepsilon=1\%$, starting at $\tau=0.95$ and stopping at the first failure on the grid with spacing 0.05 down to $0.45$. With $n=2{,}000$, $\beta=1\%$, and $\alpha=0.05$, a threshold passes only if at most 12 calibration episodes violate the tolerance. The 5\% test level applies separately to each perturbation distribution. Under 2\,mm depth noise, the test observes 7 violations at $\tau=0.60$ and 16 at $0.55$, so it selects $\tau=0.60$. With one episode per identifier, the remaining 1,999 episodes give the same threshold decisions.

\paragraph{Observation shifts.} We perturb each view before accumulation, keeping the trajectory, visibility masks, and ground truth fixed. Depth noise independently displaces each point along its camera ray with Gaussian standard deviation 2 or 5\,mm. For pose drift, each frame rotates the pose about an independent random axis by a signed angle with standard deviation $0.08^\circ$ or $0.16^\circ$ and translates it with deviation 0.6 or 1.2\,mm per axis. The 39 increments give approximately $0.5^\circ$ and $1.0^\circ$ RMS rotational drift from the first to the last frame. Each shift is evaluated with three perturbation seeds.

\subsection{Per-frame latency}
Table~\ref{tab:supp-timing} measures the released online operator with
each host on an RTX 4090, batch size one and a compiled radius-search
kernel. After one complete warm-up episode, we time the first two test
episodes per category in the fixed shuffled order, 640 frames per host.
Inputs and weights are resident on the GPU. Synchronized wall-clock
intervals measure input sampling, the host call, and the online step
including output assembly and admission. The total spans all three
stages and excludes disk I/O and offline accuracy evaluation.
We report medians over frames, so the sum of the three component medians can differ slightly from the median total.

\begin{table}[ht]
\centering\small
\begin{tabular*}{\columnwidth}{@{\extracolsep{\fill}}lrrrr@{}}
\toprule Backbone & Sample & Infer & Update & Total \\
\midrule
PCN & 0.1 & 1.1 & 0.9 & 2.1 \\
SnowflakeNet & 0.1 & 10.6 & 1.0 & 11.8 \\
CRA-PCN & 0.1 & 48.3 & 1.0 & 49.3 \\
PoinTr & 0.1 & 11.4 & 0.9 & 12.4 \\
PointAttN & 0.1 & 12.3 & 1.1 & 13.5 \\
SeedFormer & 0.1 & 26.4 & 0.9 & 27.4 \\
GeoFormer & 0.1 & 19.8 & 0.9 & 20.8 \\
SVDFormer & 0.1 & 19.9 & 1.1 & 21.1 \\
SymmCompletion & 0.1 & 13.8 & 0.9 & 14.9 \\
ODGNet & 0.1 & 46.2 & 1.0 & 47.3 \\
AdaPoinTr & 0.1 & 11.0 & 1.0 & 12.1 \\
P2C & 0.1 & 0.6 & 0.7 & 1.4 \\
Simba & 0.1 & 164.1 & 1.0 & 165.2 \\
\bottomrule
\end{tabular*}
\caption{Median milliseconds per frame on 16 test episodes per host. The update includes building the emitted output.}
\label{tab:supp-timing}
\end{table}

\newpage
\section{Extended Streaming-Reliability Results}
\label{sec:supp-reliability}

\subsection{Native hosts, categories and uncertainty}
Table~\ref{tab:supp-native} gives the native values underlying the
relative changes in main-paper Table~1. For example, PoinTr and
SVDFormer reach nearly identical final F-scores, but have markedly
different Held scores before the operator is applied.
Table~\ref{tab:supp-category} breaks down the wrapped AdaPoinTr results
using the same episode records. The overall take-back rate pools all
valid episode--frame pairs across categories.

\begin{table}[ht]
\centering\small
\setlength{\tabcolsep}{2pt}
\begin{tabular*}{\columnwidth}{@{\extracolsep{\fill}}lrrrrr@{}}
\toprule Host & CD & F@2 & Unseen CD & TB & Held \\
\midrule
PCN & 14.05 & 0.786 & 20.44 & 0.550 & 4.03 \\
SnowflakeNet & 11.03 & 0.831 & 22.99 & 1.118 & 4.49 \\
CRA-PCN & 8.59 & 0.871 & 22.31 & 1.027 & 6.64 \\
PoinTr & 8.84 & 0.911 & 14.93 & 0.212 & 26.68 \\
PointAttN & 8.47 & 0.894 & 18.10 & 1.062 & 3.84 \\
SeedFormer & 7.91 & 0.889 & 20.67 & 0.512 & 9.38 \\
GeoFormer & 8.39 & 0.917 & 16.31 & 0.358 & 8.44 \\
SVDFormer & 8.07 & 0.910 & 16.66 & 0.704 & 3.89 \\
SymmCompletion & 7.90 & 0.908 & 17.71 & 0.455 & 9.85 \\
ODGNet & 7.39 & 0.912 & 18.25 & 0.467 & 11.14 \\
AdaPoinTr & 7.27 & 0.928 & 15.06 & 1.728 & 5.82 \\
P2C & 25.95 & 0.635 & 49.83 & 7.574 & 0.88 \\
Simba & 19.57 & 0.831 & 23.29 & 0.297 & 2.30 \\
\bottomrule
\end{tabular*}
\caption{Native re-decoding of all 13 hosts on the 4,663 test episodes. Chamfer distances are scaled by $10^3$. F@2 is the F-score at 2\,cm. Take-back (TB) and Held
are percentages.}
\label{tab:supp-native}
\end{table}

\begin{table}[t]
\centering\small
\begin{tabular*}{\columnwidth}{@{\extracolsep{\fill}}lrrrr@{}}
\toprule Category & CD & TB & Held & Coverage \\
\midrule
Airplane & 5.99 & 0.022 & 49.11 & 84.48 \\
Cabinet & 6.96 & 0.200 & 43.81 & 81.86 \\
Car & 8.98 & 0.233 & 35.18 & 71.19 \\
Chair & 6.95 & 0.105 & 45.96 & 83.75 \\
Lamp & 6.87 & 0.072 & 58.19 & 88.82 \\
Sofa & 7.66 & 0.162 & 36.36 & 76.62 \\
Table & 7.32 & 0.109 & 34.88 & 77.78 \\
Watercraft & 6.46 & 0.051 & 53.10 & 81.12 \\
All & 7.16 & 0.113 & 42.56 & 80.40 \\
\bottomrule
\end{tabular*}
\caption{Per-category results of AdaPoinTr with \method{} on the test split, using the counts in Table~\ref{tab:supp-splits}. CD is scaled by $10^3$, and TB, Held and coverage are percentages.}
\label{tab:supp-category}
\end{table}

\paragraph{Paired uncertainty.}
We resample the 4,659 test identifiers with replacement 10,000 times
(seed 1211), keeping all episodes and both methods together within an
identifier. We recompute each arm's take-back numerator and denominator
per replicate. The 95\% percentile intervals for wrapped AdaPoinTr are
$[7.11,7.22]$ for CD, $[0.109,0.117]\%$ for take-back,
$[42.21,42.90]\%$ for Held and $[80.14,80.65]\%$ for coverage.
For wrapped minus native, the intervals are $[-0.112,-0.100]$ for
CD, $[-1.671,-1.560]$ percentage points for take-back, and $[36.43,37.04]$ percentage points for Held, so all three paired differences exclude zero.

\newpage
\subsection{Temporal baselines on AdaPoinTr}
All four outputs use the same raw predictions saved for the fine-tuned AdaPoinTr in main-paper Table~1. We compare
native re-decoding, exponential moving average (EMA) smoothing,
freezing the first prediction, and \method{}.

For the smoothing control, each buffered point moves 30\% of the way
toward its nearest current prediction if the distance is at most 2\,cm.
A match resets the point's age. An unmatched point expires after five
consecutive misses. Current predictions farther than 2\,cm from the
updated buffer are appended, and uniform sampling limits the buffer
to 16,384 points. A separate control freezes the first nonempty
prediction for the remaining frames. Thirty test episodes start with an
empty input. Both controls emit nothing before the first observation.

On the 4,663 test episodes, \method{} lowers final CD from 7.27 to 7.16, while unseen CD increases from 15.06 to 15.20 (Table~\ref{tab:supp-controls}).
Smoothing reaches 15.81\% Held and \method{} reaches 42.56\%.
Freezing the first prediction gives 58.11\% Held, since later frames cannot retract its points.
Its final CD is 14.50, compared with 7.16 for \method{}.

\onecolumn
{\centering\small
\begin{tabular}{lrrrrrr}
\toprule Output & Final CD & F@2 & Unseen CD & TB (\%) & Held (\%) & Coverage (\%) \\
\midrule
Native & 7.27 & 0.928 & 15.06 & 1.728 & 5.82 & --- \\
EMA & 8.57 & 0.934 & 14.08 & 0.112 & 15.81 & --- \\
Freeze first & 14.50 & 0.781 & 31.43 & 0.000 & 58.11 & --- \\
CommitStream & 7.16 & 0.927 & 15.20 & 0.113 & 42.56 & 80.40 \\
\bottomrule
\end{tabular}
\captionof{table}{Temporal baselines on the 4,663 test episodes, all built from the same raw predictions of the OrbitScan-fine-tuned AdaPoinTr in main-paper Table~1. Coverage measures the final committed set, which only \method{} maintains.}
\label{tab:supp-controls}
\par}
\medskip
{\centering\small
\begin{tabular}{lrrrrr@{\hspace{1.6em}}rrr}
\toprule & \multicolumn{5}{c}{Window $k$ at $\eta=2$\,mm} & \multicolumn{3}{c}{Tolerance $\eta$ at $k=5$} \\
\cmidrule(lr){2-6}\cmidrule(lr){7-9}
Arm & 1 & 2 & 5 & 10 & 20 & 0.1\,mm & 5\,mm & 10\,mm \\
\midrule
Native & 82.66 & 20.76 & 5.82 & 3.00 & 1.11 & 4.95 & 13.95 & 41.93 \\
EMA & 83.35 & 61.41 & 15.81 & 4.03 & 1.23 & 3.78 & 58.21 & 78.30 \\
Freeze first & 58.11 & 58.11 & 58.11 & 58.11 & 58.09 & 58.11 & 58.11 & 58.11 \\
CommitStream & 83.47 & 48.90 & 42.56 & 38.69 & 30.29 & 42.25 & 45.36 & 58.19 \\
\bottomrule
\end{tabular}
\captionof{table}{Mean Held (\%) for the four outputs in Table~\ref{tab:supp-controls} when either the window length $k$ or the match tolerance $\eta$ changes while the other stays at its main value. The main setting uses a five-frame window ($k=5$) and a 2\,mm match tolerance.}
\label{tab:supp-horizon}
\par}

\subsection{Sensitivity of Held}
Increasing $k$ requires a point to have a neighbor in more preceding
outputs. Increasing $\eta$ allows larger revisions to qualify as matches. For each setting in Table~\ref{tab:supp-horizon}, we recompute persistence on each arm's emitted points, score the surviving points against the full target at 2\,cm, and average over the $41-k$ eligible windows. For $k=1$ the whole output enters the F-score. Lengthening the window from five to twenty frames changes Held from 5.82\% to 1.11\% for the fine-tuned native host and from 42.56\% to 30.29\% with \method{}. Smoothing moves buffered points slightly at every frame, which a looser tolerance or a shorter window counts as persistence. EMA thus exceeds \method{} at $\eta=5$ and 10\,mm and at $k=2$. At $\eta=0.1$\,mm, \method{} keeps 42.25\% because committed points never move.

\section{Additional Qualitative Results}
\label{sec:supp-qualitative}

{\centering
\includegraphics[width=6.7in]{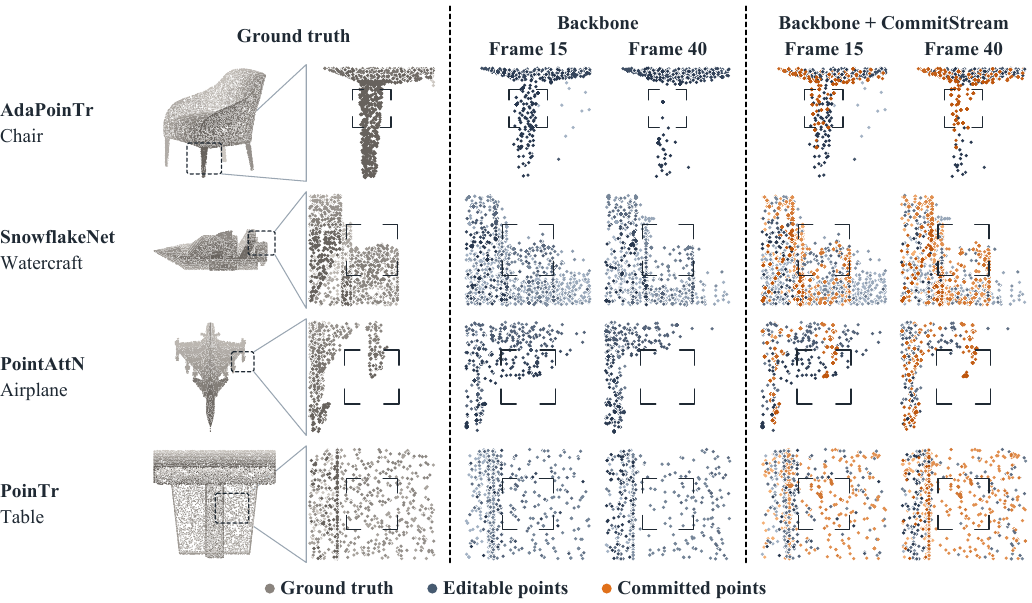}
\captionof{figure}{Four additional \bench{} test objects. At frames 15 and 40, brackets mark the same region in a fixed view of the zoomed ground-truth area. In the first row, the backbone loses part of the chair leg by frame 40, while \method{} retains it.}
\label{fig:supp-examples-one}
\par}

\twocolumn[{\centering
\includegraphics[width=6.7in]{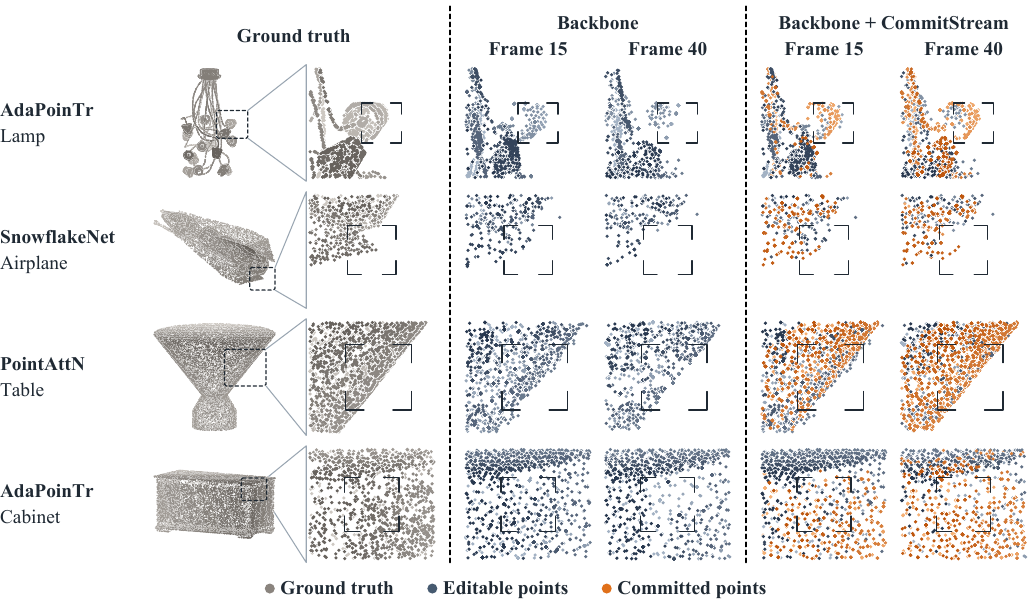}
\captionof{figure}{Four further test objects selected to illustrate retraction, arranged as in Figure~\ref{fig:supp-examples-one}. All backbone points are editable. With \method{}, orange points are committed and stay fixed in all later frames, while blue points remain editable.}
\label{fig:supp-examples-two}
\par\bigskip}]
\section{Additional Related Work}
\label{sec:additional-related}

A new view can confirm a surface that a completer previously had to infer. Reconstruction methods fuse depth or features across views \citep{kinectfusion,sun2021neuralrecon}, account for uncertainty in partial scans \citep{zakeri2026multiview}, or use extra views during training \citep{jiang2026trace}. Images and part descriptions also guide completion \citep{luo2026rethinking,luo2026compose}. Which evidence arrives next can depend on camera control \citep{prednbv,zhang2026thinking} or, in visual search, on retrieval decisions and the ability to link clues across steps \citep{wu2026promsa,chen2026learning,xu2026beyond,wu2026vissearch}. The relevant geometry can be local, as in pose estimation \citep{zhang2025instance,zou2026rotation} and contact-sensitive manipulation or interaction \citep{lin2026fungraspzero,Huang_2026_CVPR}. \bench{} fixes the camera path so that we can compare which surfaces different methods retain given the same observations.

The cost of revisiting past evidence motivates selective reuse in volumetric streaming \citep{liu2026resstreamgs}, video token compression \citep{zhang2026rethinking,zhang2026beyond,zhang2026gstep}, frame selection \citep{zhu2026visa}, caching and code compression \citep{wen2026speccache,tang2026codeshrink}. Efficient image restoration and video quality assessment face similar computational constraints \citep{na2025rep,li2025ntire}. Selection depends on how evidence is organized. Graph methods model local structure and modality reliability \citep{zhu2026tmte,zhu2026rhea} or reconcile differences across clients \citep{zhu2026federatedmultimodal,zhu2026adaptive}. Related work studies changes in domain or input format \citep{huang2026progressive,li2026structure,yu2026format}, constructs structured data \citep{guo2025sqlforge,wang2026beyond}, filters table entries \citep{ye2026tableqa,guo2026rethinking}, and models spatial relations in diagrams and layouts \citep{chen2026electhinker,tang2025slidecoder,tang2026efficientpostergen}. \method{} combines support from nearby observations with agreement across recent predictions.

The chair leg in Figure~\ref{fig:supp-examples-one} illustrates why timing matters. It appears at frame~15 and partly disappears by frame~40. The choice of temporal unit also matters in motion synthesis \citep{huang2026choreoplan,huang2026tacd} and action understanding \citep{li2024egoexofitness,Xia_2025_ICCV}. Studies of procedural tasks and smart homes model expected actions \citep{Huang_2025_CVPR,xiao2023user} or flag deviations \citep{xiao2024make,zou2026homeguardian}. Fault analysis illustrates the distinction between detection \citep{tang2026vultriage} and localization \citep{xiao2024themis,tang2026dcvd}. Beyond final accuracy, evaluations can examine intermediate decisions and resource use \citep{ye2026rethinking,ye2026rubric,liu2026convergent}, robustness and safety \citep{liu2026benchmarking,chen2026hardsecbench}, or interactions between scoring criteria \citep{li2026serialrubric}. Held scores persistent geometry against the target, and take-back tracks the loss of confirmed points. We calibrate on complete scans \citep{rcps,ltt} because a final score can hide earlier violations.

\section*{Acknowledgments}
This work was supported by the National Natural Science Foundation of
China (Grants 62572501 and 62502551), the Guangdong Provincial
Science and Technology Plan Program (Grant 2026A0505020038),
the Guangdong Basic and Applied Basic Research Foundation
(Grant 2026A1515030048), and the Shenzhen Science and Technology
Program (Grant KJZD20230923113901004).

\setcitestyle{numbers,square}
\bibliography{references}

\end{document}